\documentclass[conference]{IEEEtran}
\usepackage{times}
\usepackage{amsmath,amssymb,bm}
\usepackage[utf8]{inputenc}
\usepackage[numbers]{natbib}
\usepackage{multicol}
\usepackage{graphicx}
\usepackage{booktabs}
\usepackage{capt-of}
\usepackage[bookmarks=true]{hyperref}
\renewcommand{\thesubsubsectiondis}{\alph{subsubsection})}
\title{DexCoRe: Hand-Only Dexterous Retargeting\\from Offline Hand--Object Interactions}
\author{%
\IEEEauthorblockN{Kai Miao\textsuperscript{1,*},~Jiayun Li\textsuperscript{2,*},~Bihui Yin\textsuperscript{2},~Yilin Mo\textsuperscript{2,\textdagger}}
\IEEEauthorblockA{%
\textsuperscript{1}LingYu Robotics\qquad
\textsuperscript{2}Department of Automation, Tsinghua University\\
Email: miaokai@dexteleop.com, \{lijiayun22, yinbh25\}@mails.tsinghua.edu.cn, ylmo@tsinghua.edu.cn\\
\footnotesize $^*$Equal contribution.\quad $^\dagger$Corresponding author.}}
\begin{document}
\IEEEoverridecommandlockouts
\IEEEaftertitletext{%
\centering
\includegraphics[width=0.94\textwidth]{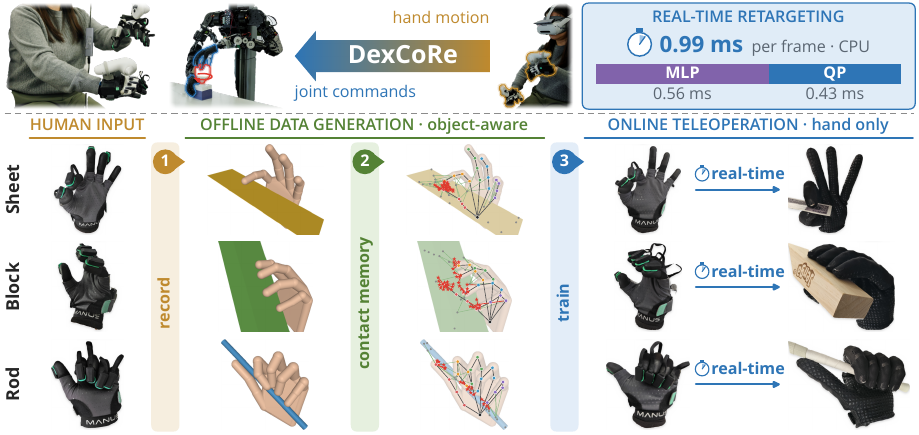}
\captionof{figure}{DexCoRe retargets glove motion to a robot hand in real time without observing objects at runtime. Top: setup and CPU latency. Bottom (sheet, block, rod): (1) glove-driven human--object interactions; (2) interaction-graph retargeting with contact memory; (3) online networks and QP for joint commands.}
\label{fig:teaser}
}
\maketitle

\begin{abstract}

Dexterous-hand teleoperation must bridge morphological differences between human and robot hands, which generally lack a canonical correspondence. Hand-only retargeters are practical to deploy but do not reliably preserve interaction geometry, whereas object-aware methods anchor contacts at the cost of runtime object perception. In precision grasping, we hypothesize that supervising a hand-only retargeter with offline contact-consistent pairs improves unseen-object interaction fidelity over existing baselines, narrows the gap to object-aware methods, and supports live teleoperation. We present DexCoRe, which generates these pairs offline from simulated glove-driven grasps via interaction graphs with contact memory, and runs a structured hand-only predictor with constrained kinematic decoding at 0.99\,ms on CPU. In preliminary unseen-object evaluation, DexCoRe outperforms DexPilot and GeoRT on most posture, contact, and control metrics while approaching an object-aware reference. Across three real-world tasks (cap unscrewing, nested-cup separation, and in-hand pen regrasp), it raises mean success from 50.0\% for DexPilot and 48.3\% for GeoRT to 88.3\% with shorter timeout-capped completion times.

\end{abstract}
\section{Introduction}

Dexterous-hand teleoperation maps human hand motion to a multi-fingered robot hand for manipulation and demonstration collection~\cite{meattini2022,anyteleop2023}. Human and robot hands, however, differ substantially in kinematic structure, such as joint axes and link proportions. Unlike free-space gesturing, dexterous manipulation relies on physical interaction with objects, where small morphological mismatches can disrupt contact and cause grasps to fail. Because the two morphologies lack a canonical mapping, retargeting faces a core question: what defines a valid correspondence?

Existing retargeting methods answer this question in three ways. Optimization-based approaches rely on manually tuned kinematic objectives, such as vector scaling, keypoint weights, and pinch heuristics~\cite{dexpilot2020,anyteleop2023}. Learning-based methods instead train networks with hand-crafted geometric objectives on hand shape and motion~\cite{geort2025}, or few-shot guidance and thumb--finger touch labels~\cite{anydexrt2026}. Both use hand motion alone and are practical to deploy, yet without objects they do not reliably preserve interaction geometry, as shown in~\cite{antotsiou2018,toporetarget2026,dexoak2026}. Conversely, object-aware methods anchor correspondence in hand--object interaction graphs and contact consistency~\cite{toporetarget2026,dexoak2026} for task-relevant alignment. Deploying them online requires runtime object perception and tracking, especially under hand occlusion.

This tension raises a central question: can we decouple correspondence definition from runtime execution, using offline hand--object interactions to generate human--robot pairs while inferring robot motion online from human hand posture alone? In precision grasping~\cite{cutkosky1989,feix2016}, the operator adapts hand posture to each target object, so hand motion reflects key cues about the intended interaction. Yet without runtime object geometry, it remains open how much of the interaction geometry a hand-only retargeter can recover on unseen objects.

\textbf{Hypothesis.} \emph{In precision grasping, supervising a hand-only retargeter with offline contact-consistent hand--object pairs achieves higher interaction fidelity than existing hand-only methods on unseen objects, narrows the gap to object-aware retargeting, and yields a system that supports effective live teleoperation.} Consistent with this view, removing object point clouds from an offline object-aware retargeter caused only modest degradation on its training tasks~\cite{dexoak2026}. However, it remains untested whether interaction-grounded pairs generalize to unseen objects in live hand-only teleoperation and where hand-only retargeting still falls short.

To test this hypothesis in live teleoperation, DexCoRe (Fig.~\ref{fig:teaser}) separates offline correspondence generation from online execution. Offline, we collect simulated glove-driven grasps and retarget them via interaction graphs~\cite{toporetarget2026} with contact memory to generate contact-consistent pairs that preserve finger posture and contact geometry. Live teleoperation additionally requires an online mapping that is smooth, responsive, and predictable under closed-loop operator adjustments~\cite{chong2021,meattini2022,geort2025}, without unintended cross-finger coupling during single-finger corrections. We therefore pair five independent finger networks and a continuously blended close-range pinch module, each using an affine-plus-residual mapping, with a constrained quadratic program (QP) that enforces kinematics, joint limits, and per-step motion bounds.

We test three falsifiable sub-hypotheses:
\begin{itemize}
\item[\textbf{H1}] \textbf{(Outperforming hand-only retargeting)} On unseen objects, DexCoRe achieves higher interaction fidelity than existing hand-only baselines and our same pipeline trained without object supervision by transferring correspondence learned from offline hand--object contacts.
\item[\textbf{H2}] \textbf{(Approaching object-aware retargeting)} On unseen objects, DexCoRe closely approaches an object-aware reference in finger posture and penetration while leaving a measurable residual gap in fine surface contact, delineating where runtime object geometry remains necessary.
\item[\textbf{H3}] \textbf{(Real-world teleoperation)} In live fine manipulation, DexCoRe improves task success and efficiency over existing hand-only baselines and our same pipeline without object supervision. Even with visual feedback for whole-hand placement and grip closure, operators still rely on the retargeter to preserve finger posture and inter-finger coordination while responding smoothly and predictably to local adjustments.
\end{itemize}
Stage~1 provides preliminary evidence consistent with H1--H3 against external baselines and our offline object-aware reference, raising mean real-world success across three tasks from 48.3\%--50.0\% to 88.3\%, while Stage~2 will conduct the full validation detailed in Sec.~\ref{sec:experiments}.

\section{Related Work}

Dexterous hand retargeting methods differ in how they define and solve human-to-robot correspondence. Optimization-based hand-only methods optimize hand-crafted kinematic targets, such as scaled vectors, pinch distances, and fingertip orientations, under kinematic and temporal-smoothing constraints~\cite{dexpilot2020,anyteleop2023,xin2026}, recently reformulated as a QP for high-frequency execution~\cite{kilohertzsafe2026}. Their correspondence, however, still relies on manual tuning and pinch heuristics without object-grounded supervision. Learning-based hand-only methods train neural networks without objects, using harmonic pose mappings with sparse reference pairs~\cite{chong2021}, unsupervised hand-geometry objectives that also promote motion preservation and control flatness~\cite{geort2025}, or self-supervised fingertip alignment with few-shot guidance and pinch classifiers~\cite{anydexrt2026}. These methods learn hand-to-hand correspondence without supervision from hand--object surface contacts. Object-aware methods instead anchor correspondence in hand--object interaction through interaction graphs~\cite{toporetarget2026}, contact-aware~\cite{dexflow2025,c2dex2026} and force-aware~\cite{functional2026} retargeting, or physics-based~\cite{spider2026} and RL-based~\cite{dexmachina2025} demonstration conversion, operating mostly offline or requiring runtime object perception. Most closely related, DexOAK~\cite{dexoak2026} amortizes interaction-graph retargeting from hand keypoints and object point clouds, noting modest degradation when objects are omitted on training tasks.

In contrast, DexCoRe uses offline hand--object interaction~\cite{toporetarget2026} solely to supervise a structured hand-only predictor with constrained QP decoding~\cite{kilohertzsafe2026} for live teleoperation. Unlike DexOAK~\cite{dexoak2026}, which treats object removal as a training-task ablation, DexCoRe excludes object inputs by design and explicitly tests unseen-object generalization and where runtime object geometry remains necessary.

\section{Method}

\begin{figure*}[t]
\centering
\includegraphics[width=0.98\textwidth]{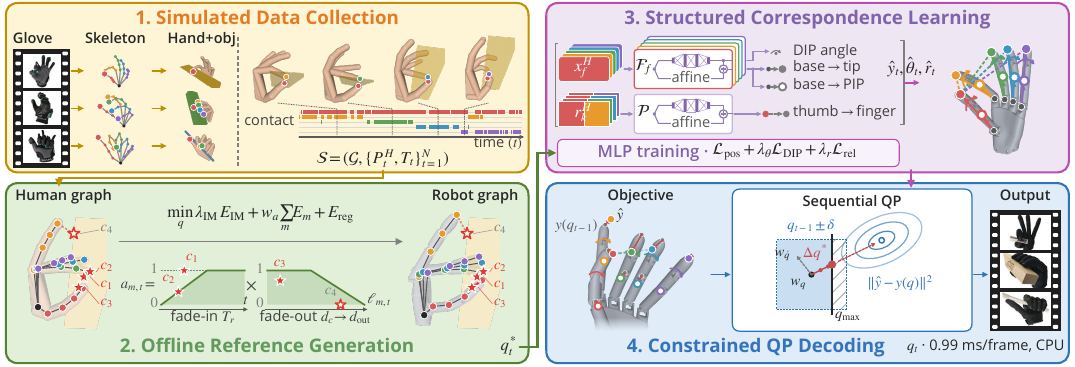}
\caption{Overview of DexCoRe. (1) Glove-driven simulation records keypoints and object poses; (2) offline interaction-graph retargeting with contact anchors generates references; (3) five finger networks and a pinch network predict geometric targets, decoded by (4) a constrained QP into joint commands.}
\label{fig:overview}
\vspace{-6pt}
\end{figure*}

At each step $t$, online hand-only retargeting maps $n_H$ palm-frame human hand keypoints $P_t^H\in\mathbb R^{n_H\times 3}$ to an $n_R$-DoF robot joint command $q_t^R\in\mathbb R^{n_R}$ that preserves the intended interaction geometry. Following Fig.~\ref{fig:overview}, we collect simulated glove-driven interactions offline (Sec.~\ref{sec:data}) and retarget them into continuous, contact-consistent robot references $q_t^{R*}$ (Sec.~\ref{sec:reference}). Online, a structured predictor trained on $(P_t^H,q_t^{R*})$ maps $P_t^H$ to robot geometric targets (Sec.~\ref{sec:predictor}), which a constrained QP decodes into smooth, feasible commands $q_t^R$ (Sec.~\ref{sec:qp}), separating learned correspondence from known robot kinematics and joint limits.

\subsection{Simulated Hand--Object Data Collection}
\label{sec:data}

We collect hand--object interactions in MuJoCo by driving a virtual human hand with 21 standard keypoints extracted from a motion-capture glove to manipulate simulated objects. Simulation directly provides exact object geometry and per-frame poses without vision-based object tracking. To cover diverse finger postures and contact geometries, we select objects of varying shapes and sizes. On each object, the operator performs fingertip precision grasps, including two-finger pinches across all four thumb--finger pairs and multi-finger holds, transitioning between modes via inter-finger sliding. Each recording captures a continuous contact sequence from initial fingertip contact to release and is stored as $\mathcal S=(\mathcal G,\{P_t^H,T_t\}_{t=1}^{N})$ over $N$ frames, where $\mathcal G$ is the object geometry and $T_t\in SE(3)$ is its palm-frame pose.

\subsection{Offline Reference Generation with Contact Memory}
\label{sec:reference}

\noindent\textbf{Interaction-Graph Retargeting.}
Following TopoRetarget~\cite{toporetarget2026}, we build paired human--object and robot--object interaction graphs at each frame $t$ with vertices $V_t^H=[P_t^H;O_t]$ and $V_t^R(q^R)=[P_t^R(q^R);O_t]$. Here, $P_t^R(q^R)$ contains the robot keypoints $p_{j,t}^R(q^R)$ from forward kinematics corresponding to $p_{j,t}^H\in P_t^H$, while $O_t$ is a fixed set of points sampled on the object surface $\mathcal G$ and transformed by $T_t$. Both graphs share edges from the Delaunay tetrahedralization of $V_t^H$ with normalized weights $w_{ij}\propto e^{-\kappa\lVert v_i^H-v_j^H\rVert_2}$ ($\kappa>0$, $v_i^H\in V_t^H$). With Laplacian coordinates $\Delta_i(V)=\sum_{j\in\mathcal N_t(i)}w_{ij}(v_i-v_j)$ over neighbors $\mathcal N_t(i)$ ($\Delta_i^H\!=\!\Delta_i(V_t^H)$, $\Delta_i^R\!=\!\Delta_i(V_t^R)$), we minimize
\begin{equation}
E_{\mathrm{IM}}(q^R)=\frac{1}{|V_t^H|}\sum\nolimits_{i}\bigl\lVert\Delta_i^R(q^R)-\Delta_i^H\bigr\rVert_2^2
\label{eq:eim}
\end{equation}
frame by frame plus bone-direction and posture regularization $E_{\mathrm{reg}}(q^R)$, over joint-limit and penetration bounds $\mathcal Q_t$~\cite{toporetarget2026}.

\noindent\textbf{Contact Memory.}
Because $O_t$ is fixed across a sequence, a contacting fingertip may lack a nearby object vertex, leaving its contact position weakly constrained. We therefore maintain a memory of contact anchors that record fingertip contact points on the object surface, maintaining temporally smooth contact constraints across frames despite brief fingertip drift.

Whenever the distance from any human fingertip keypoint $p_{f,t}^H$ ($f\in\{1,\dots,5\}$) to the object surface falls below a threshold $d_c$, we create an anchor by storing the closest surface point to $p_{f,t}^H$ in the object frame as $\bar c_m$ and recording its creation time $t_m$. We discard a new anchor if it is close to an existing one and keep at most $K$ anchors in a first-in, first-out memory. We focus on fingertip--object contacts because fine manipulation requires precise fingertip localization, whereas broader contacts on other finger segments or the palm remain represented by $O_t$.

At frame $t$, each stored anchor is transformed into the palm frame as $c_{m,t}=T_t\bar c_m$ and added offline to both interaction graphs as a shared vertex, with the Delaunay tetrahedralization recomputed per frame and $a_{m,t}$ providing smooth temporal activation. Penalizing its unnormalized Laplacian discrepancy between the two graphs yields an additional soft objective:
\begin{equation}
E_m(q^R)=\Bigl\lVert a_{m,t}\sum\nolimits_{j\in\mathcal N_t(m)}k_{mj}\bigl(p_{j,t}^R(q^R)-p_{j,t}^H\bigr)\Bigr\rVert_2^2,
\label{eq:anchor}
\end{equation}
where $\mathcal N_t(m)$ contains the hand keypoints adjacent to anchor $m$ in the graph, $k_{mj}=\exp(-\kappa_c\lVert c_{m,t}-p_{j,t}^H\rVert_2)$ weights each keypoint by its proximity to $c_{m,t}$, and $a_{m,t}\in[0,1]$ controls the temporal activation of the contact term. We choose $\kappa_c$ so that $k_{mj}$ decays over a few millimeters, making the sum dominated by the contacting fingertip.

For temporal continuity, $a_{m,t}$ combines linear fade-in and fade-out:
\begin{equation}
a_{m,t}=\min\Bigl(1,\frac{t-t_m+1}{T_r}\Bigr)\operatorname{clip}\Bigl(\frac{d_{\mathrm{out}}-\ell_{m,t}}{d_{\mathrm{out}}-d_c},0,1\Bigr),
\label{eq:gate}
\end{equation}
where $\ell_{m,t}$ is the distance from $c_{m,t}$ to the nearest fingertip, ramping in over $T_r$ steps and fading out over $[d_c,d_{\mathrm{out}}]$.

Sequentially solving $q_t^{R*}=\arg\min_{q^R\in\mathcal Q_t}\lambda_{\mathrm{IM}}E_{\mathrm{IM}}+w_a\sum_m E_m+E_{\mathrm{reg}}$ over $\mathcal S$, where $\lambda_{\mathrm{IM}}$ and $w_a$ weight the interaction-graph and contact terms, yields the reference trajectory $\{q_t^{R*}\}_{t=1}^{N}$.

\subsection{Structured Correspondence Learning}
\label{sec:predictor}

To learn human-to-robot correspondence from $(P_t^H,q_t^{R*})$, we rigidly align $P_t^H$ to the robot palm via the wrist and finger bases and train a structured predictor comprising six hand-only modules: five independent finger networks to prevent cross-finger interference, and one pinch network for close-range thumb--finger coordination, each pairing affine mappings with a residual multi-layer perceptron (MLP).

\noindent\textbf{Finger Networks.}
For each finger $f\in\{1,\dots,5\}$ (thumb to little), let $b_f^\bullet,s_f^\bullet,p_f^\bullet$ ($\bullet\in\{H,R\}$) denote the aligned finger-base, proximal interphalangeal (PIP), and fingertip keypoints on the human ($H$) and robot ($R$) hands. For the thumb, the metacarpophalangeal and interphalangeal joints take the roles of the PIP and distal interphalangeal (DIP) joints. We represent the geometry of both human and robot fingers by their base-to-PIP and base-to-fingertip vectors $x_f^\bullet=[s_f^\bullet-b_f^\bullet;\,p_f^\bullet-b_f^\bullet]\in\mathbb R^6$: the base-to-PIP vector determines the two joint angles at the finger base (flexion and abduction), while the base-to-fingertip vector further constrains the PIP and DIP angles. However, during QP decoding, recovering the PIP and DIP angles from $x_f^R$ alone becomes ill-conditioned near a straight DIP joint. Each finger network $\mathcal F_f$ therefore also predicts the robot DIP angle $\hat\theta_f$ alongside $\hat x_f^R$, yielding $(\hat x_f^R,\hat\theta_f)=\mathcal F_f(x_f^H)$.

Since corresponding human and robot finger vectors are approximately related by an affine mapping, we parameterize $\hat x_f^R=A_f x_f^H+c_f+\Delta x_f(x_f^H)$, where $A_f\in\mathbb R^{6\times 6}$ is block-diagonal with a $3\times 3$ block per 3D vector, $c_f\in\mathbb R^6$, and $\Delta x_f$ is a learned MLP residual, whereas the scalar DIP angle $\hat\theta_f$ is predicted directly by the MLP. We initialize $(A_f,c_f)$ by least squares and the final residual-MLP layer to zero, so training starts from this affine prior for smooth, predictable responses, with all parameters optimized jointly.

\noindent\textbf{Pinch Network and Training.}
To capture close-range thumb--finger coordination without accumulating errors from subtracting independently predicted fingertips, we introduce a pinch network $\mathcal P$ to jointly predict the robot thumb-to-finger vectors from their human counterparts, $\{\hat r_k^R\}_{k=2}^{5}=\mathcal P(\{r_k^H\}_{k=2}^{5})$, where $r_k^\bullet=p_k^\bullet-p_1^\bullet$ ($k\in\{2,\dots,5\}$). Each pinch vector uses the same per-vector affine-plus-residual parameterization. All networks are trained jointly against targets computed from $q_t^{R*}$ with the mean-squared-error loss $\mathcal L_{\mathrm{pred}}=\mathcal L_{\mathrm{pos}}+\lambda_\theta\mathcal L_{\mathrm{DIP}}+\lambda_r\mathcal L_{\mathrm{rel}}$, where the three terms supervise $\hat x_f^R$, $\hat\theta_f$, and $\hat r_k^R$, respectively. During training only, we upweight the losses of contacting fingers and active pinch vectors from offline recordings, while requiring no object inputs at runtime.

\subsection{Constrained QP Decoding}
\label{sec:qp}

At each time step $t$, we decode the predicted targets into $q_t^R$ via constrained optimization. Let $y(q^R)$, $\theta(q^R)$, and $r_k^R(q^R)$ denote the stacked finger vectors $\{x_f^R(q^R)\}_{f=1}^{5}$, the five DIP angles, and the thumb-to-finger vectors from forward kinematics, with stacked predictions $\hat y_t,\hat\theta_t$ and tracking residuals $e_y=\hat y_t-y(q^R)$, $e_\theta=\hat\theta_t-\theta(q^R)$, and $e_{r,k}=\hat r_{k,t}^R-r_k^R(q^R)$:
\begin{equation}
\begin{aligned}
q_t^R&=\arg\min_{q^R}\;\lVert e_y\rVert_2^2+w_\theta\lVert e_\theta\rVert_2^2+\sum_{k=2}^{5}w_p\gamma_{k,t}\lVert e_{r,k}\rVert_2^2\\
&\quad+w_q\lVert q^R-q_{t-1}^R\rVert_2^2+w_{\dot q}\lVert q^R-2q_{t-1}^R+q_{t-2}^R\rVert_2^2\\
\mathrm{s.t.}&\;\;q_{\min}^R\le q^R\le q_{\max}^R,\quad\lvert q^R-q_{t-1}^R\rvert\le\delta.
\end{aligned}
\label{eq:qp}
\end{equation}
In the objective, the first three terms track the predicted finger vectors, DIP angles, and pinch vectors, with $\gamma_{k,t}\in[0,1]$ continuously ramping each pinch term from $0$ to $1$ as the human thumb--finger distance $\lVert r_{k,t}^H\rVert_{2}$ decreases below a threshold $d_{\mathrm{on}}$, avoiding discrete switching while preserving finger independence elsewhere. The last two terms penalize changes in joint position and velocity to promote smooth motion. The elementwise constraints enforce joint limits $q_{\min}^R,q_{\max}^R$ and per-step motion bounds $\delta$ to prevent abrupt command jumps. Because network predictions enter only as soft geometric targets while robot kinematics and constraints are enforced explicitly, every command remains feasible, and other joints can compensate when one saturates. Following Kilohertz-Safe~\cite{kilohertzsafe2026}, we solve~\eqref{eq:qp} in real time by iteratively linearizing $y(q^R)$ and $r_k^R(q^R)$ around the current state, yielding a QP in the joint increment.

\begin{table}[t]
\centering
\caption{\normalfont\footnotesize\textbf{Preliminary unseen-object evaluation} on the held-out cup. Best hand-only results in bold; $^\dagger$offline object-aware reference with contact memory (CM).}
\label{tab:stage1_cup}
\vspace{-4pt}
\setlength{\tabcolsep}{1.8pt}
\begin{tabular}{@{}lccccccc@{}}
\toprule
& \multicolumn{2}{c}{Posture} & \multicolumn{2}{c}{Contact} & \multicolumn{2}{c}{Control} & \\
\cmidrule(lr){2-3}\cmidrule(lr){4-5}\cmidrule(lr){6-7}
\textbf{Method} & $E_{\mathrm{prec}}\!\downarrow$ & Bone$\downarrow$ & CC@5$\uparrow$ & Pen.$\downarrow$ & Jit.$\downarrow$ & Coup.$\downarrow$ & Lat.$\downarrow$ \\
& (mm) & ($^\circ$) & (\%) & (\%) & ($^\circ$) & & (ms) \\
\midrule
DexPilot~\cite{dexpilot2020} & \textbf{9.5} & 21.7 & 36.4 & 63.4 & 0.8 & 0.117 & 1.4 \\
GeoRT~\cite{geort2025} & 23.5 & 33.1 & 19.5 & 81.3 & 0.9 & 0.065 & \textbf{0.26} \\
\textbf{DexCoRe} & 12.0 & \textbf{7.4} & \textbf{45.9} & \textbf{27.4} & \textbf{0.6} & \textbf{0.050} & 0.99 \\
\midrule
TopoRetarget+CM$^\dagger$~\cite{toporetarget2026} & 11.9 & 7.8 & 59.2 & 27.7 & 1.7 & 0.048 & 13.2 \\
\bottomrule
\end{tabular}
\vspace{-6pt}
\end{table}

\section{Experiments}
\label{sec:experiments}

\noindent\textbf{Stage~1 Setup.}
We use Manus gloves, taking the standard 21-keypoint subset without the four metacarpal bases, and 20-DoF Wuji hands. Using one operator throughout, we collect 57,427 left-hand and 63,648 right-hand simulated precision-grasp frames across nine training objects. We evaluate unseen-object generalization on 981 left-hand contact frames of a held-out paper cup against DexPilot~\cite{dexpilot2020} calibrated to the operator's hand scale, GeoRT~\cite{geort2025} retrained on the same skeleton, and our offline contact-memory TopoRetarget reference~\cite{toporetarget2026}.

All methods are evaluated under identical per-frame rigid keypoint alignment. Adapting~\cite{toporetarget2026,dexoak2026}, we measure four posture and contact metrics: contact-keypoint error $E_{\mathrm{prec}}$ as mean robot--human distal-keypoint distance over contacting finger segments in contact frames, bone error (Bone) as mean angular error across all 15 finger bones, 5\,mm contact coverage (CC@5) as the share of fingertip-contact frames with all contacting robot distal links within signed distance field (SDF) $|\mathrm{SDF}|\le 5$\,mm, and excess penetration (Pen.) as the share of contact frames where max robot penetration exceeds the human hand's by $>2$\,mm. We add two control metrics: jitter (Jit.) as RMS second-order joint difference $\Delta^2 q_t^R$ and cross-finger coupling (Coup.) as the mean ratio of the four non-active fingers' to the active finger's max endpoint joint change across eight single-finger segments spanning all five fingers, plus CPU latency (Lat., measured single-threaded with batch size~1 on an AMD Ryzen~5 9600X).

For real-world teleoperation on the Wuji hands, a single operator evaluates DexCoRe against DexPilot and GeoRT over 20 trials per method on each of three fine-manipulation tasks with unseen physical objects: bimanual bottle-cap unscrewing, bimanual nested-cup separation, and single-hand pen regrasp. Nested-cup separation pinches thin rims bimanually to separate two stacked paper cups, whereas pen regrasp rotates a pen in-hand from the index, middle, and ring fingers into a thumb--index--middle pinch.

\begin{figure}[t]
\centering
\includegraphics[width=0.86\columnwidth]{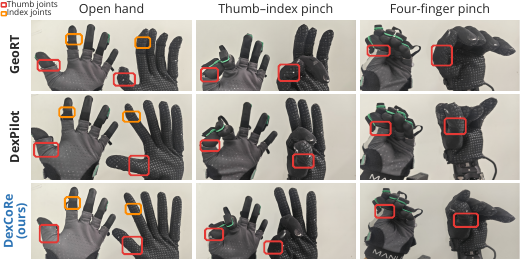}
\caption{\textbf{Real-robot posture comparison} across open-hand, thumb--index, and four-finger pinch gestures from synchronized live teleoperation (left: glove; right: robot). Boxes mark thumb/index posture and fingertip opposition.}
\label{fig:teleop_compare}
\vspace{-6pt}
\end{figure}

\noindent\textbf{Stage~1 Preliminary Findings.}
In unseen-object simulation (Table~\ref{tab:stage1_cup}), DexCoRe outperforms both hand-only baselines on all posture, contact, and control metrics except $E_{\mathrm{prec}}$, while running in 0.99\,ms on CPU. Although DexPilot achieves a lower $E_{\mathrm{prec}}$ by directly minimizing fingertip-position error without collision constraints, it incurs much larger bone error and excess penetration. DexCoRe also closely approaches our offline contact-memory TopoRetarget reference on posture and penetration, with marginally lower bone error and penetration under QP temporal smoothing versus frame-by-frame optimization, while surpassing it in real-time speed and smoothness and leaving a residual gap mainly in fine surface contact. Qualitatively (Fig.~\ref{fig:teleop_compare}), DexCoRe best preserves hand shape, fingertip opposition, and relative alignment. In live teleoperation (Table~\ref{tab:stage1_real}), these advantages translate into higher success and shorter timeout-capped completion across all three tasks, most decisively on nested-cup separation and in-hand pen regrasp. These findings provide preliminary evidence consistent with H1--H3 against external baselines and our offline object-aware reference.

\begin{table}[t]
\centering
\caption{\normalfont\footnotesize\textbf{Preliminary real-world teleoperation evaluation.} Success rate (Succ., 20 trials/method/task) and all-trial completion time (mean$\pm$std; failures/timeouts capped at 45\,s, 60\,s, and 60\,s). Best results in bold.}
\label{tab:stage1_real}
\vspace{-4pt}
\setlength{\tabcolsep}{1.5pt}
\begin{tabular}{@{}lcccccc@{}}
\toprule
& \multicolumn{2}{c}{Cap Unscrewing} & \multicolumn{2}{c}{Cup Separation} & \multicolumn{2}{c}{Pen Regrasp} \\
\cmidrule(lr){2-3}\cmidrule(lr){4-5}\cmidrule(lr){6-7}
\textbf{Method} & Succ.$\uparrow$ & Time$\downarrow$ & Succ.$\uparrow$ & Time$\downarrow$ & Succ.$\uparrow$ & Time$\downarrow$ \\
& (\%) & (s) & (\%) & (s) & (\%) & (s) \\
\midrule
DexPilot~\cite{dexpilot2020} & 80 & $30.5\!\pm\!9.5$ & 65 & $41.2\!\pm\!18.1$ & 5 & $57.3\!\pm\!11.9$ \\
GeoRT~\cite{geort2025} & 90 & $28.9\!\pm\!8.1$ & 20 & $54.6\!\pm\!13.7$ & 35 & $42.5\!\pm\!24.6$ \\
\textbf{DexCoRe} & \textbf{100} & $\bm{24.6\!\pm\!4.2}$ & \textbf{90} & $\bm{19.6\!\pm\!16.5}$ & \textbf{75} & $\bm{26.1\!\pm\!21.8}$ \\
\bottomrule
\end{tabular}
\end{table}

\noindent\textbf{Stage~2 Plan.}
To test \textbf{H1}, we will extend simulation evaluation to 8--10 unseen everyday objects against DexPilot, GeoRT, AnyTeleop-Position~\cite{anyteleop2023}, AnyDexRT~\cite{anydexrt2026}, and DexCoRe-NoObj, which uses the same predictor and QP decoder trained on object-free kinematic references from the strongest of these hand-only baselines. While reporting all Table~\ref{tab:stage1_cup} metrics, we treat Bone, Pen., and CC@5 as primary metrics, averaged equally across objects. We evaluate DexCoRe against DexCoRe-NoObj to isolate offline object supervision from architectural and QP gains, and against external baselines to test improvement over existing hand-only methods. H1 is supported if DexCoRe improves Bone, Pen., and CC@5 over all external baselines and improves at least one contact metric (Pen.\ or CC@5) over DexCoRe-NoObj without degrading the remaining primary metrics; otherwise it is refuted, showing that offline object supervision alone, without runtime object geometry, fails to improve unseen-object contact fidelity. Using the same offline recordings, we will also evaluate cross-morphology generalization in simulation on a second robot hand with distinct kinematics against core hand-only baselines and DexCoRe-NoObj.

To test \textbf{H2}, on H1's unseen objects we measure absolute residual gaps on Bone, Pen., and CC@5 against our matched contact-memory TopoRetarget reference to isolate the cost of omitting runtime object geometry, and against vanilla TopoRetarget as a published object-aware method. H2 is supported if DexCoRe stays close to both references on Bone and Pen.\ while retaining a clearly larger residual gap on CC@5 against the contact-memory reference, delineating where runtime object geometry remains necessary; otherwise it is refuted, showing either that hand-only cues fail to approach object-aware posture and penetration, or that fine surface contact requires no runtime geometry.

To test \textbf{H3}, we will evaluate 4--5 unseen-object real-world fine-manipulation tasks with 10--20 trials per method per task in randomized, blinded order against DexPilot, GeoRT, AnyDexRT, and DexCoRe-NoObj, reporting success rate and timeout-capped completion time. H3 is supported if DexCoRe improves task success, or timeout-capped completion time at comparable success, over both DexCoRe-NoObj and all external baselines; otherwise it is refuted, indicating that online architecture, QP decoding, or operator visual feedback already accounts for the closed-loop teleoperation performance.

Finally, on H1's unseen-object simulation benchmark, we will run two ablations on posture, contact, and control metrics: (i) online architecture, comparing an end-to-end MLP predicting $q_t^R$ directly without QP, a coupled whole-hand MLP predicting the same QP targets, an affine-only structured predictor with QP, and our full predictor with QP, all trained on the same contact-memory references; and (ii) offline supervision, training our full predictor and QP with hand-only interaction graphs (without $O_t$), vanilla TopoRetarget (with $O_t$, without contact memory or contact-weighted loss), and our full contact-memory pipeline.

\section{Limitations}
\label{sec:limitations}

Because DexCoRe uses only hand kinematics at runtime, it lacks object geometry for fine surface contact on unseen objects and force feedback for explicit force control. Moreover, its contact memory and pinch module focus on fingertip precision grasps rather than whole-hand power grasps.

\section{Conclusion}
\label{sec:conclusion}

DexCoRe decouples offline contact-consistent correspondence from real-time hand-only execution via a structured predictor and constrained QP. Preliminary results show stronger interaction and control fidelity than hand-only baselines, close agreement with an object-aware reference on posture and penetration, and mean real-world success rising from 48.3\%--50.0\% to 88.3\% with faster timeout-capped completion. Future work will extend to diverse robot hands and cross-operator hand normalization.

\bibliographystyle{plainnat}
\bibliography{references}

\end{document}